\documentclass[conference]{IEEEtran}
\IEEEoverridecommandlockouts
\usepackage{cite}
\usepackage{multirow}
\usepackage{amsmath,amssymb,amsfonts}
\usepackage{algorithmic}
\usepackage{graphicx}
\usepackage{textcomp}
\usepackage{comment}
\usepackage{xcolor}
\usepackage{tabularx}
\usepackage{url}

\usepackage{booktabs}
\usepackage{multirow}
\usepackage{makecell}
\usepackage{graphicx}

\def\BibTeX{{\rm B\kern-.05em{\sc i\kern-.025em b}\kern-.08em
    T\kern-.1667em\lower.7ex\hbox{E}\kern-.125emX}}
\begin{document}

\title{KQT-Med: Medical Question Answering via Knowledge Quantum Transformers}
\author{%
\IEEEauthorblockN{%
Peng Guo\IEEEauthorrefmark{3}, 
Yujian Liang\IEEEauthorrefmark{3}, 
and Xiang Zhu\IEEEauthorrefmark{1}(Corresponding author)}
%and Author 15\IEEEauthorrefmark{3}}

%
\IEEEauthorblockA{\IEEEauthorrefmark{1}Laboratoire Images, Signaux et Systèmes Intelligents (LISSI) EA 3956, Université Paris Est Créteil (UPEC), 122 rue Paul Armangot \\
Vitry sur Seine, 94400, Paris, France\\
Emails: xiang.zhu@u-pec.fr}%%
\IEEEauthorblockA{\IEEEauthorrefmark{3}Guangzhou Zhiyi Vector Cloud Technology, Guangzhou, China}
Email: guopeng@zhiyixiangliang.com, liangyujian@zhiyixiangliang.com}%  \\
%}

\maketitle
\begin{abstract}
The advent of Large Language Models (LLMs) and other advances in Artificial Intelligence (AI) has revolutionized natural language processing across a wide range of domains. However, applying these to high-stakes domains, such as medical question answering, presents significant challenges, particularly in ensuring factual accuracy and navigating complex, multi-step reasoning. This paper explores the use of KQT-Med, a system that utilizes specialized quantum machine learning to collaborate and automate the Medical Question Answering task. We integrate the generative capabilities of LLMs with the structured reasoning of quantum technique to retrieve information, generate answers, and confirm their accuracy. Our method achieves strong performance on the MedQA-USMLE and MedMCQA datasets, demonstrating notable performances of 90.40\% on MedQA-USMLE and 81.40\% on MedMCQA, highlighting its reliability and consistency in high-stakes medical applications.
\end{abstract}


\section{Introduction}
\label{sec: intro}
Recent advances in LLMs, such as GPT-4~\cite{b1}, have significantly advanced natural language processing (NLP), allowing more accurate comprehension and generation of human language. One of LLM's most prominent and long-standing applications is question answering (QA), which focuses on providing precise answers to user queries based on a specific context or knowledge base. QA has attracted significant interest in both research and industry and is widely recognized as a key function of LLM-powered systems.

In the medical domain, LLMs have shown promising results in tasks such as answering medical exam questions~\cite{b2, b3}, supporting clinical decision-making~\cite{b4}, assisting biomedical research~\cite{b5}, and predicting patient outcomes~\cite{b6}. However, medical QA remains a complex and high-stakes challenge due to the specialized terminology of the domain, the need for multistep reasoning, and the critical importance of factual precision~\cite{b7, b2}.

Despite their potential, traditional LLMs face notable limitations. First, they are prone to hallucinations, generating incorrect or misleading answers, especially when dealing with nuanced, domain-specific content, such as in legal, financial, or medical contexts. Second, traditional LLMs operate as monolithic models without the ability to verify their outputs or interact with external environments, such as databases for retrieving up-to-date information or tools for performing calculations and validations.

To address these challenges, we propose KQT-Med (Knowledge Quantum Transformers), a novel framework designed to answer medical questions, inspired by the quantum machine learning. 

The proposed framework integrates knowledge retrieval, a classical Transformer, and a quantum-enhanced Transformer for knowledge-based question answering. The retrieved knowledge is subsequently processed by the classical Transformer, where positional encoding and multi-head self-attention generate the intermediate representation . For each attention head, query, key, and value projections are computed and aggregated through the attention mechanism.

The quantum Transformer further refines vector by introducing a quantum-enhanced value projection matrix. This quantum matrix replaces or augments the conventional value projection and enables quantum-based feature transformation within each attention head. The resulting representations are combined, normalized, and processed by feed-forward layers to obtain output. Finally, the answer-generation layer integrates the extracted knowledge and Transformer representations to produce the final output.

Our key contributions are as follows:

\begin{itemize}
    \item We introduced KQT-Med, a knowledge augmented and quantum-enhanced transformer designed to deliver accurate and informative answers to medical questions.
    
    \item We integrated Retrieval Augmented Generation with our proposed hybrid Quantum Transformer architecture, which empowers the system with advanced quantum machine learning capabilities and leads to substantially improved quality in generated output.
    
    \item We evaluated KQT-Med on the MedQA-USMLE~\cite{b8} and MedMCQA~\cite{b30} datasets, demonstrating notable improvements of 90.40\% on MedQA-USMLE and 81.40\% in accuracy on MedMCQA.

\end{itemize}

The rest of the paper covers related work in Section \ref{sec:relatedworks}, details of the proposed model in Section \ref{sec:proposedapproach}, experimental results in Section \ref{sec:results}, and concludes with final remarks in Section \ref{sec:conclusion}.

\section{related work}
\label{sec:relatedworks}
The inherent complexity of Medical Question Answering (QA) lies in its demand for responses that seamlessly integrate accuracy, explainability, robust evidence, and clinical relevance. To address these multifaceted challenges, researchers explore three key advancements: Retrieval Augmented Generation, Multi-Agent Systems, and Quantum Machine Learning, each offering unique contributions to solving specific components of the problem.

\subsection{Retrieval Augmented Generation}
Retrieval Augmented Generation has emerged as a powerful approach to reduce hallucinations in LLMs, particularly in high-stakes domains such as medicine. RAG improves the accuracy of facts by retrieving relevant information from external sources, often structured as vector databases, which serve as dynamic knowledge libraries that complement the internal representations of the model~\cite{b9}. This is particularly valuable in healthcare, where the reliability and factual correctness of information are paramount~\cite{b11}. 
To mitigate hallucinations, several works have explored retrieval-augmented architectures. Notably, Lewis et al.~\cite{b32} introduced RAG as a general-purpose fine-tuning framework that combines generative capabilities with a retriever component to ground responses in retrieved evidence. Building on this concept, Li et al.~\cite{b31} proposed ChatDoctor, a medical chatbot fine-tuned on LLaMA using medical domain knowledge sourced from real-world patient-physician conversations and introductions. By integrating both online and offline medical knowledge bases, ChatDoctor demonstrates improved performance in answering medical questions accurately, especially regarding up-to-date medical terminology and diseases.
The RAG pipeline typically involves four key stages: query generation, document retrieval, context integration, and response generation. An input query is first transformed into search queries used to retrieve pertinent documents. These documents are then integrated into the model's context, allowing the LLM to generate responses grounded in both external and internal knowledge.
\subsection{Multi-Agent Systems}
To overcome the limitations of traditional QA pipelines and standalone LLM-based systems, LLM-based agents have emerged as a more effective solution. These systems leverage a multi-agent architecture in which multiple autonomous agents collaborate to handle complex tasks. By incorporating mechanisms such as information sharing, role specialization, and coordinated feedback, multi-agent systems can achieve higher efficiency, scalability, and reliability compared to single-agent approaches~\cite{b7}, allowing each agent to focus on specific subtasks and improve overall reasoning and adaptability. 

In medical question answering, multi-agent systems use multiple LLMs as specialized agents for tasks like symptom analysis, diagnosis, and treatment planning. This approach mimics expert collaboration, improving response quality for complex queries by breaking tasks into smaller, manageable parts handled by dedicated agents. 

The MedAgents framework~\cite{b13} assigns doctor roles to LLM agents and uses consensus voting, but lacks a strong control mechanism, making it prone to collective hallucinations. Its static structure and reliance on zero-shot reasoning further limit adaptability. This architecture improves both the accuracy and interpretability of medical responses. Recent studies further demonstrate the growing capacity of LLMs to reason, utilize external tools, follow complex instructions, and maintain context in multi-turn interactions~\cite{b15}. Additional progress has been made through the development of domain-specific models, such as Google's Med-PaLM series~\cite{b16}. Since 2023, research has increasingly focused on intelligent medical agents designed to comprehend specialized medical terminology, perform complex reasoning, and participate in collaborative workflows~\cite{b17}.

Building on this trend, the integration of LLMs with Multi-Agent Systems offers a promising direction. It combines the deep understanding of LLMs with the flexibility and coordination of multi-agent frameworks, improving performance and adaptability in solving complex, domain-specific tasks.

\subsection{Quantum machine learning}

\textbf{Qubits.}
The power of quantum computation stems from its fundamentally unique way of storing and manipulating information. Unlike a conventional bit, a quantum bit (\textit{qubit}) can exist in a linear combination of the two computational basis states $|0\rangle$ and $|1\rangle$:

\begin{equation}
|\psi\rangle = \alpha |0\rangle + \beta |1\rangle,
\qquad
\alpha,\beta \in \mathbb{C},
\end{equation}

subject to the normalization condition

\begin{equation}
|\alpha|^2 + |\beta|^2 = 1.
\end{equation}

This property, known as \textit{quantum superposition}, enables an $n$-qubit quantum system to represent a linear combination of up to $2^n$ computational basis states simultaneously. In contrast, a classical register composed of $n$ bits can represent only one of the $2^n$ possible binary states at a given time. This exponentially growing state space constitutes one of the fundamental sources of the computational potential of quantum systems.

\textbf{Quantum Circuits.}
Quantum computation is performed by manipulating the states of qubits through a \textit{quantum circuit}. A quantum circuit consists of an ordered sequence of operations known as \textit{quantum gates}. These gates transform quantum states through unitary operations. For a quantum state $|\psi\rangle$, the action of a quantum gate can be expressed as

\begin{equation}
|\psi\rangle \rightarrow U|\psi\rangle,
\end{equation}

where $U$ denotes a unitary matrix satisfying

\begin{equation}
U^{\dagger}U = UU^{\dagger} = I.
\end{equation}

Because unitary transformations preserve the norm of a quantum state, the probability amplitudes remain properly normalized throughout the computation.

The output of a quantum circuit is obtained through \textit{measurement}. For a single-qubit state

\begin{equation}
|\psi\rangle = \alpha |0\rangle + \beta |1\rangle,
\end{equation}

measurement in the computational basis collapses the state probabilistically to either $|0\rangle$ or $|1\rangle$. According to the Born rule, the corresponding measurement probabilities are

\begin{equation}
P(0) = |\alpha|^2,
\qquad
P(1) = |\beta|^2,
\end{equation}

with

\begin{equation}
P(0) + P(1) = 1.
\end{equation}

Designing an effective quantum circuit for a computational task is non-trivial. A practical and robust quantum circuit should satisfy several important requirements. First, it should accurately implement the desired quantum transformation. Second, it should complete the computation using an efficient number of quantum gates and circuit layers. Third, the circuit should be realizable on available quantum hardware with sufficiently high fidelity. These considerations are particularly important for current noisy intermediate-scale quantum (NISQ) devices, where gate errors, limited coherence times, and hardware connectivity constraints can significantly affect computational performance.

\section{Proposed Approach} \label{sec:proposedapproach}

QCT-Med is a framework that enhances the task of answering medical questions by integrating a knowledge retriever and a specialist built on a hybrid architecture that combines a Classical Transformer and Quantum Transformer, generating precise answers. This approach ensures reliable, high-quality medical information by leveraging the strengths of quantum machine learning  and LLMs, improving overall accuracy and robustness. Despite the transformer-based LLM's ability to understand and generate coherent responses, it occasionally produces incorrect or unverified answers. To resolve this challenge, the knowledge retrieval layer provides the system with relevant knowledge. Furthermore, integrating transformers with quantum machine learning models enhances  knowledge analysis beyond the capabilities of traditional transformers.

\begin{figure*}[htbp]
\centerline{\includegraphics[width=1.0\linewidth]{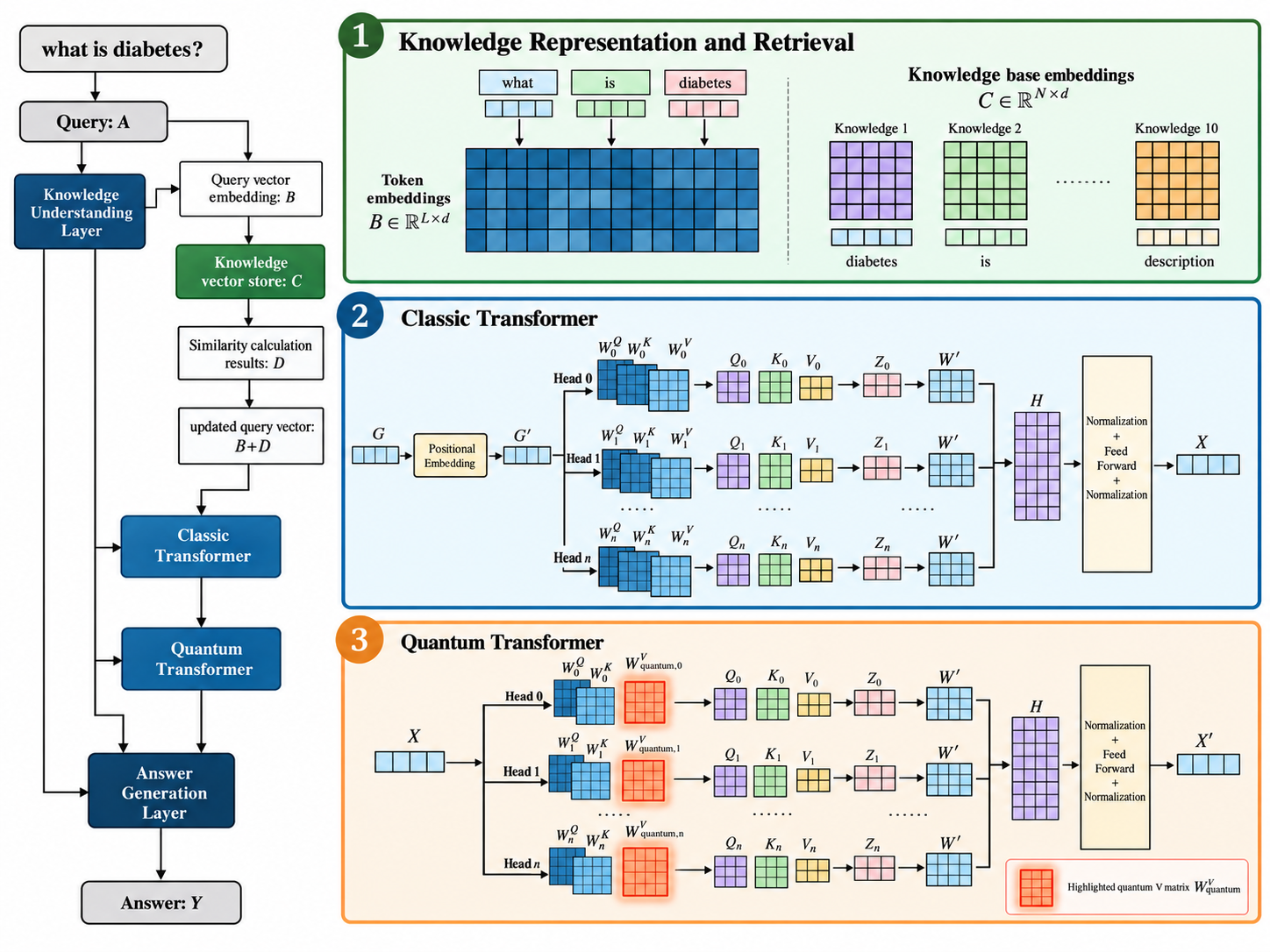}}
\caption{Architecture of the proposed retrieval-augmented quantum Transformer framework for knowledge-based question answering. The framework consists of three main components: (1) a knowledge representation and retrieval module, (2) a classical Transformer module, and (3) a quantum Transformer module. Given an input query $A$, the knowledge-understanding layer generates the query embedding $B$ and retrieves relevant information from the knowledge vector store $C$ according to the similarity scores $D$. The retrieved representation is subsequently processed by the classical Transformer, where positional encoding and multi-head attention generate the intermediate representation $X$. The quantum Transformer further refines this representation using quantum-enhanced attention operations. In particular, the quantum value projection matrix $W^{V,\mathrm{quantum}}$ is highlighted to emphasize the quantum transformation applied to the value representation in each attention head. The resulting representations are aggregated, normalized, and processed by feed-forward layers to obtain $X'$, which is finally passed to the answer-generation layer to produce the output $Y$.} 
\label{fig knowledge quantum transformer pipeline}
\end{figure*}

\subsection{Knowledge Retrieval Specialist}
\subsubsection{Knowledge Preprocessing}
To perform Retrieval Augmented Generation, medical documents undergo a preprocessing process for efficient retrieval and accurate question answering. Medical records are transformed into structured JSON files, where each knowledge unit, such as paragraphs, concepts, or key facts, is standardized and annotated with metadata for precise indexing and search operations. This allows for effective semantic matching with user queries. Overall, this preprocessing organizes the knowledge base, enhancing the system's ability to deliver accurate and relevant responses through RAG.

\subsubsection{Knowledge Vectorization}
This step focuses on the transformation of structured knowledge, initially extracted into JSON files, into dense vector representations for efficient retrieval. To improve retrieval accuracy and efficiency, our system integrates three distinct search methodologies, each leveraging different levels of semantic granularity. The first approach, \textbf{direct search within the \texttt{vector\_whole} store}, conducts a global search across the full content embeddings of all documents. This method provides comprehensive coverage, but can be computationally expensive due to the large search space. The second method, \textbf{name-based search}, initiates retrieval using the \texttt{vector\_name} index, which contains document titles. After identifying relevant document names, the system performs a focused search within the corresponding entries in the \texttt{vector\_doc} store. This hierarchical approach reduces the search space and improves precision. The third strategy, \textbf{abstract-based search}, first queries the \texttt{vector\_abs} index, which stores summarized representations of the documents. Once relevant abstracts are found, the search is refined within the associated full documents. Empirically, this method achieves the best balance between efficiency and accuracy, as abstracts serve as informative and concise semantic proxies. All searches are powered by vector similarity computations using FAISS, with cosine similarity as the distance metric for ranking the top-$k$ most relevant results.
Following the data structuring phase, the system proceeds to transform textual inputs into vector representations suitable for similarity-based retrieval. This begins with a tokenization process, in which raw text is decomposed into discrete units of tokens using a pre-trained tokenizer~\cite{b25}. Each token is then assigned to a dense vector using the Stella embedding model, effectively converting the input sequence into a numerical form that preserves semantic relationships. If we denote the sequence of tokens as $V = (V_1, V_2, \ldots, V_n)$, then the corresponding embedding vectors are represented as $VE = (VE_1, VE_2, \ldots, VE_n)$, where each $VE_i$ is a high-dimensional vector that captures the contextual meaning of the token $V_i$. This vectorization step enables a consistent and meaningful comparison between queries and knowledge entries.

\subsubsection{Semantic Similarity calculation}
Once embedded, the vectors are stored and used to match the similarity to the incoming queries. For a given query vector $V$, the system compares it with a set of database vectors $\{K_1, K_2, ..., K_m\}$ that represent the knowledge base. The retrieval process seeks to identify the most semantically similar entries by minimizing the distance between $V$ and each $K_i$, formalized as:

\begin{equation}
Z = \arg\min_i \| V - K_i \|
\label{eq:vector_search}
\end{equation}

To perform this matching efficiently, the system employs cosine similarity, a widely used metric that captures the angular distance between vectors irrespective of magnitude. The cosine similarity between the query vector $V$ and a knowledge vector $K_i$ is defined as:

\begin{equation}
\text{Cosine}(V, K_i) = \frac{V \cdot K_i}{\|V\| \cdot \|K_i\|}
\label{eq:cosine_similarity}
\end{equation}

Here, $V \cdot K_i$ is the dot product of the vectors, and $\|V\|$, $\|K_i\|$ denote their respective magnitudes. This approach ensures robust similarity computation, especially in high-dimensional embedding spaces. Similarity calculations are performed using the FAISS library, enabling fast and scalable nearest-neighbor searches across large datasets\cite{b27}.

\subsubsection{Knowledge Ranking and Selection}
The system generates a ranked list of candidate knowledge entries based on similarity scores, which reflect the semantic relevance between the query and each entry. Higher scores indicate stronger matches. The top-$k$ most relevant results are then selected for downstream generation or response modules. This ranking mechanism ensures that only the most relevant knowledge is retrieved, improving the system's effectiveness. The layer handles this process in our multi-agent LLM architecture.

\subsection{Classical Transformer}
The second layer in our model simulates the role of a medical specialist. Its primary task is to reason over the question, a set of multiple answer choices, and the top-20 knowledge passages retrieved by the first agent. This reasoning process is implemented using an architecture combining a classical transformer and a quantum transformer, which enables the model to leverage both linguistic context and domain-specific knowledge to infer the correct answer.

The input to the transformer, comprising the question, candidate answers, and relevant passages, is first tokenized as a sequence of discrete tokens. Each token is then mapped to a trainable embedding vector, resulting in the initial input embedding matrix denoted by \( \mathbf{X} \). However, since the Transformer architecture is inherently permutation-invariant, it lacks the ability to understand the order of tokens unless positional information is explicitly provided. To address this, positional encodings \( \mathbf{P} \) are added to the token embeddings. These encodings inject sequence order into the model, allowing it to better capture the linguistic structure and dependencies across the input sequence. The resulting position-aware embeddings \( \mathbf{E} \) are computed as follows:

\begin{equation}
\mathbf{E} = \mathbf{X} + \mathbf{P}
\end{equation}

This enriched representation enables the model to leverage semantic meaning (via embeddings) and positional context (via encodings), enhancing its capacity to process and understand natural language effectively.

Position-aware embeddings \( \mathbf{E} \) are then processed through a transformer encoder made up of multiple layers of multi-head self-attention and feedforward networks. Each layer includes residual connections and layer normalization to maintain stability and support efficient gradient flow during training.

The self-attention mechanism enables each token in the sequence to attend to every other token, thereby capturing global dependencies irrespective of their positions. Within this mechanism, the model computes three distinct projections from the input embeddings: the query \( \mathbf{Q} \), key \( \mathbf{K} \), and value \( \mathbf{V} \) matrices. These matrices are essential components of the attention computation and are obtained through learned linear transformations as follows:

\begin{equation}
\mathbf{Q} = \mathbf{E} \mathbf{W}^Q \quad
\mathbf{K} = \mathbf{E} \mathbf{W}^K \quad
\mathbf{V} = \mathbf{E} \mathbf{W}^V
\end{equation}

where \( \mathbf{W}^Q, \mathbf{W}^K, \mathbf{W}^V\) are the parameter matrices that transform the input query, key, and value data into higher-dimensional spaces for better feature extraction.  \\
The core of the self-attention mechanism lies in the computation of scaled dot-product attention, defined as:

\begin{equation}
\text{Attention}(\mathbf{Q}, \mathbf{K}, \mathbf{V}) = \text{softmax}\left( \frac{\mathbf{Q} \mathbf{K}^\top}{\sqrt{d_k}} \right) \mathbf{V}
\end{equation}

In this formulation, the dot product between the query \( \mathbf{Q} \) and the transposed key \( \mathbf{K}^\top \) measures the similarity between each pair of queries and key vectors, allowing the model to assess how much focus each token should place on the others. The result is scaled by \( \sqrt{d_k} \), where \( d_k \) is the dimensionality of the key vectors, to mitigate the risk of large values that can cause vanishing gradients during training.

The softmax function is then applied to the scaled scores to produce normalized attention weights, which sum to one and represent the relative importance of each token in the sequence. These weights are subsequently used to compute a weighted sum of the value vectors \( \mathbf{V} \), thereby generating the final attention output.
\begin{comment}
This mechanism enables the model to dynamically focus on the most relevant parts of the input, enhancing the precision and efficiency of information extraction. It also allows the Transformer to handle multiple queries simultaneously, making it highly effective for processing complex and context-rich sequences.
The transformer architecture employs a multi-head self-attention mechanism to effectively capture diverse types of relationships within the input. This design allows the model to focus on different subspaces of the input representation simultaneously, enabling it to manage complex data dependencies and produce contextually rich outputs—an essential capability for systems that require dynamic and nuanced responses.
\end{comment}
This mechanism helps the model focus on relevant input parts, improving accuracy and enabling efficient handling of complex, context-rich sequences.

The Transformer uses multi-head self-attention to capture different relationships in the input, allowing it to handle complex dependencies and generate rich, context-aware outputs.

Multi-Head Attention (MHA) serves as a core component of this mechanism. It enables the model to compute attention multiple times in parallel across different heads, with each head learning unique patterns or dependencies in the data. The outputs of these parallel attention heads are then concatenated and linearly projected to form the final output. Formally, MHA is defined as:
\begin{equation}
\text{MultiHead}(\mathbf{Q}, \mathbf{K}, \mathbf{V}) = \text{Concat}(\text{head}_1, \dots, \text{head}_h) \mathbf{W}^O
\end{equation}

This parallelized attention mechanism enhances the model's representational capacity and enables it to generate more accurate and context-aware results.
where each attention head is computed as: \begin{equation}
\text{head}_i = \text{Attention}(\mathbf{Q}_i, \mathbf{K}_i, \mathbf{V}_i)
\end{equation}
where \( \mathbf{W}^O\) is the output transformation matrix. \\
Each attention output is passed through a position-wise feed-forward network. Residual connections and layer normalization are applied.

After passing through multiple transformer layers, the final contextualized representations capture the essential semantic and relational information. These representations are then passed through a linear layer and a softmax function to generate a probability distribution over the answer choices.
\begin{equation}
\hat{y} = \text{softmax}(\mathbf{W}_a \mathbf{h} + \mathbf{b}_a)
\end{equation}

where \( \mathbf{h} \) is the pooled representation, \( \mathbf{W}_a \) and \( \mathbf{b}_a \) are the learned parameters, and \( \hat{y}\) represents the confidence scores of the model on the set of candidate answers \( A \).

This Transformer effectively integrates retrieved knowledge into the question-answering process, supporting informed and context-aware medical reasoning.

\subsection{Quantum-Enhanced Masked Multi-Head Attention}

\begin{figure}[htbp]
\centerline{\includegraphics[width=1.0\linewidth]{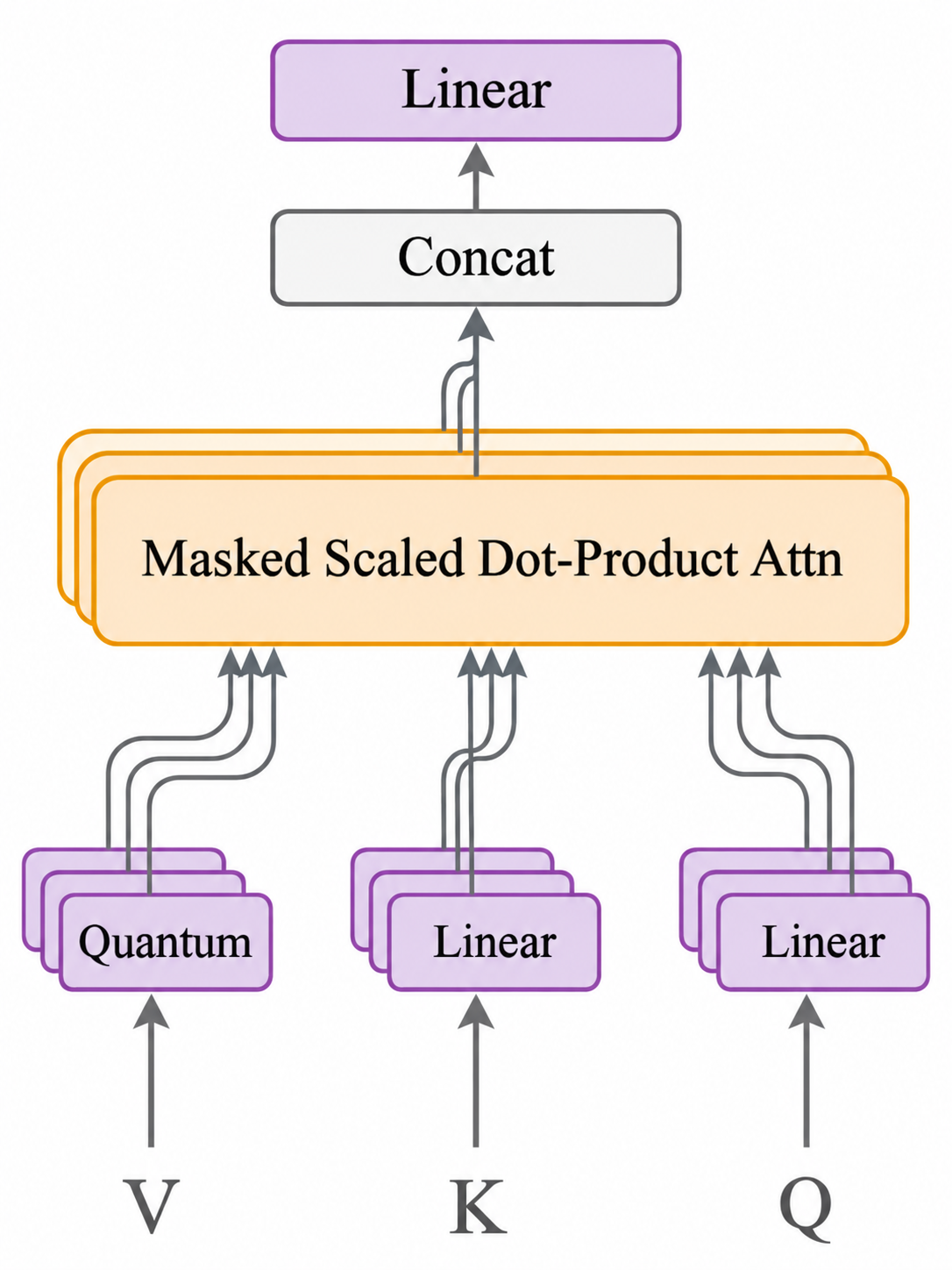}}
\caption{Architecture of the quantum-enhanced masked multi-head attention mechanism. The query ($Q$) and key ($K$) representations are projected through linear layers, while the value ($V$) representation is processed by quantum modules. The resulting representations are used in multiple masked scaled dot-product attention heads, whose outputs are concatenated and subsequently transformed by a final linear projection layer.} 
\label{fig:quantum_attention}
\end{figure}

Figure~\ref{fig:quantum_attention} illustrates a quantum-enhanced masked multi-head attention architecture. The proposed module follows the general structure of multi-head self-attention while introducing a quantum transformation into the value representation. Given an input representation $\mathbf{X}$, the query, key, and value matrices are denoted by $\mathbf{Q}$, $\mathbf{K}$, and $\mathbf{V}$, respectively. The query and key representations are projected through conventional linear transformations, whereas the value representation is processed using a quantum transformation.

For the $h$-th attention head, the query and key representations are computed as

\begin{equation}
\mathbf{Q}_{h} = \mathbf{Q}\mathbf{W}_{h}^{Q},
\end{equation}

\begin{equation}
\mathbf{K}_{h} = \mathbf{K}\mathbf{W}_{h}^{K},
\end{equation}

where $\mathbf{W}_{h}^{Q}$ and $\mathbf{W}_{h}^{K}$ are learnable projection matrices. In contrast to conventional Transformer architectures, in which the value representation is obtained through another linear projection, the proposed architecture applies a quantum transformation to $\mathbf{V}$:

\begin{equation}
\mathbf{V}_{h}^{Q} =
\mathcal{Q}_{h}(\mathbf{V};\boldsymbol{\theta}_{h}),
\end{equation}

where $\mathcal{Q}_{h}(\cdot)$ represents the quantum transformation associated with the $h$-th attention head and $\boldsymbol{\theta}_{h}$ denotes its trainable quantum circuit parameters. This transformation can encode the classical input into a quantum state, apply parameterized quantum operations, and obtain the corresponding output through quantum measurement.

The masked scaled dot-product attention for each head is expressed as

\begin{equation}
\mathbf{A}_{h}
=
\operatorname{Softmax}
\left(
\frac{
\mathbf{Q}_{h}\mathbf{K}_{h}^{T}
}{
\sqrt{d_{k}}
}
\right),
\end{equation}

where $d_{k}$ denotes the dimensionality of the key representation. The attention output of the $h$-th head is subsequently calculated as

\begin{equation}
\mathbf{H}_{h}
=
\mathbf{A}_{h}\mathbf{V}_{h}^{Q}.
\end{equation}

Therefore, the complete quantum-enhanced masked scaled dot-product attention operation can be written as

\begin{equation}
\mathbf{H}_{h}
=
\operatorname{Softmax}
\left(
\frac{
(\mathbf{Q}\mathbf{W}_{h}^{Q})
(\mathbf{K}\mathbf{W}_{h}^{K})^{T}
}{
\sqrt{d_{k}}
}
\right)
\mathcal{Q}_{h}(\mathbf{V};\boldsymbol{\theta}_{h}).
\end{equation}

Multiple attention heads are computed independently. Their outputs are concatenated along the feature dimension:

\begin{equation}
\mathbf{H}_{\mathrm{concat}}
=
\operatorname{Concat}
\left(
\mathbf{H}_{1},
\mathbf{H}_{2},
\ldots,
\mathbf{H}_{H}
\right),
\end{equation}

where $H$ represents the total number of attention heads. Finally, the concatenated representation is projected through an output linear layer:

\begin{equation}
\mathbf{Y}
=
\mathbf{H}_{\mathrm{concat}}
\mathbf{W}^{O}
+
\mathbf{b}^{O},
\end{equation}

where $\mathbf{W}^{O}$ and $\mathbf{b}^{O}$ denote the trainable weight matrix and bias of the output projection layer.

Compared with conventional multi-head attention, the principal modification of this architecture lies in the value branch. While the query and key representations retain classical linear projections, the value representation is generated through a quantum transformation. Consequently, the attention weights are still determined by the scaled similarity between queries and keys, whereas the information aggregated by these weights contains quantum-transformed features. This hybrid design preserves the computational structure of masked multi-head attention while introducing quantum representation learning into the attention mechanism.

\subsection{Token-Based Quantum Layer}

\begin{figure*}[htbp]
\centerline{\includegraphics[width=1.0\linewidth]{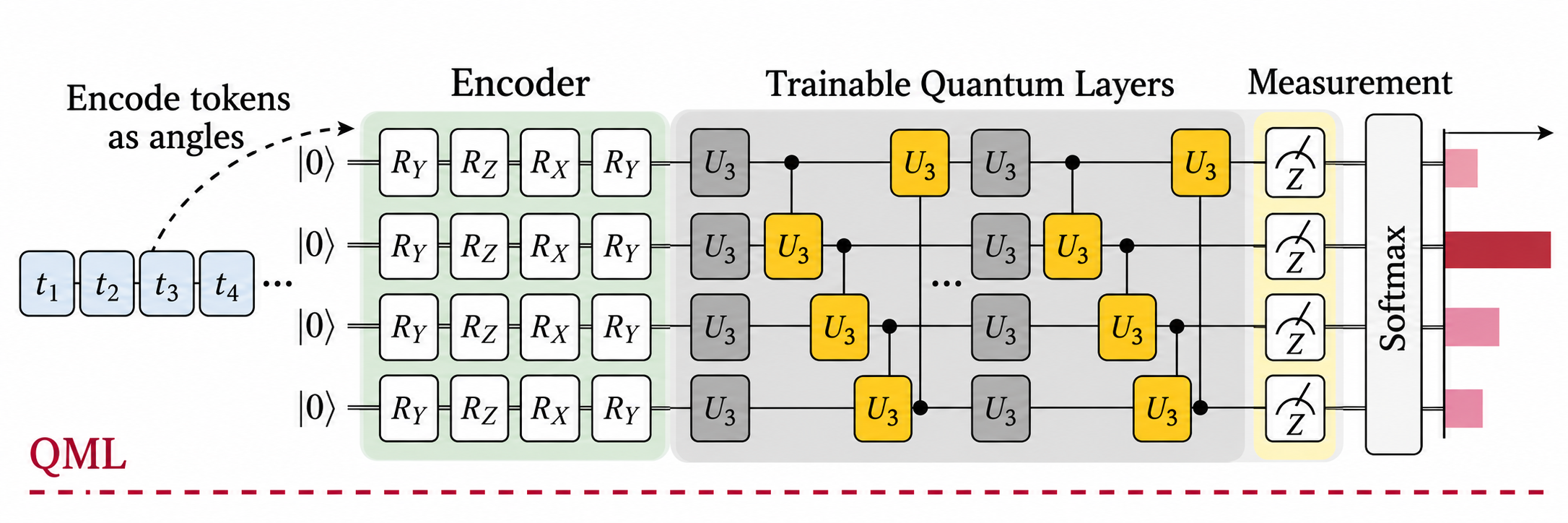}}
\caption{Token-based quantum layer architecture. Input tokens are transformed into continuous features and encoded as rotation angles through $R_Y$, $R_Z$, and $R_X$ gates. The encoded quantum state is subsequently processed by multiple trainable variational layers composed of parameterized $U_3$ gates and entangling operations. Pauli-$Z$ measurements are performed on the output qubits, and the resulting expectation values are converted into class probabilities using a classical softmax function.} 
\label{fig:quantum layer}
\end{figure*}

Figure~\ref{fig:quantum layer} illustrates a representative quantum machine learning (QML) architecture designed for token-based classification tasks. The proposed architecture considers discrete textual tokens as the classical input and transforms their numerical representations into rotation angles. The overall framework consists of four major components: token-to-angle encoding, a quantum encoder, trainable variational quantum layers, and quantum measurement followed by classical softmax post-processing. This hybrid quantum--classical structure enables classical linguistic information to be embedded into a parameterized quantum state, processed through quantum transformations, and finally converted into class probabilities.

Let an input sequence contain $M$ tokens,
\begin{equation}
    \mathcal{T}
    =
    \left[
    t_1,t_2,\ldots,t_M
    \right],
\end{equation}
where $t_i$ denotes the $i$-th token in the input sequence. Depending on the natural language processing task, the tokens may correspond to words, subwords, characters, or vocabulary indices. Since raw discrete token indices are not directly suitable as parameters of quantum rotation gates, each token is first transformed into a continuous numerical representation. This representation may be obtained from a classical embedding function,
\begin{equation}
    \mathbf{e}_i
    =
    f_{\mathrm{emb}}(t_i),
\end{equation}
where
\begin{equation}
    \mathbf{e}_i
    \in
    \mathbb{R}^{d}
\end{equation}
denotes the $d$-dimensional embedding vector associated with token $t_i$.

Before the quantum encoding stage, the token embeddings may be normalized and projected into a lower-dimensional representation compatible with the available number of qubits. A general classical projection can be expressed as
\begin{equation}
    \mathbf{h}
    =
    W_{\mathrm{p}}
    \mathbf{e}
    +
    \mathbf{b}_{\mathrm{p}},
\end{equation}
where $W_{\mathrm{p}}$ and $\mathbf{b}_{\mathrm{p}}$ denote a projection matrix and bias vector, respectively. The projected features are subsequently mapped into rotation angles,
\begin{equation}
    \boldsymbol{\phi}
    =
    f_{\mathrm{angle}}(\mathbf{h}),
\end{equation}
where $f_{\mathrm{angle}}(\cdot)$ transforms the classical feature range into an interval suitable for quantum rotations. For example, a normalized feature $h_i\in[0,1]$ can be converted into
\begin{equation}
    \phi_i
    =
    \pi h_i.
\end{equation}
Alternative mappings may employ the interval $[-\pi,\pi]$ or $[0,2\pi]$, depending on the desired quantum state representation.

The token encoding process therefore establishes the mapping
\begin{equation}
    t_i
    \longrightarrow
    \mathbf{e}_i
    \longrightarrow
    \phi_i,
\end{equation}
which converts symbolic language information into continuous parameters that can be applied to quantum gates. This process is conceptually represented in Fig.~\ref{fig:quantum layer} by the token sequence
\begin{equation}
    t_1,t_2,t_3,t_4,\ldots
\end{equation}
and the corresponding operation ``Encode tokens as angles.''

The quantum circuit is initialized with all qubits in the computational basis state $|0\rangle$. For an $n$-qubit quantum processor, the initial state is given by
\begin{equation}
    |\psi_0\rangle
    =
    |0\rangle^{\otimes n}.
\end{equation}
In the example shown in Fig.~\ref{fig:quantum layer}, four qubits are employed, resulting in the initial state
\begin{equation}
    |\psi_0\rangle
    =
    |0000\rangle.
\end{equation}
The quantum encoder subsequently transforms this state according to the input-dependent angular parameters.

The encoder consists of sequential rotation gates $R_Y$, $R_Z$, $R_X$, and $R_Y$ applied to each qubit. The elementary rotation operators are defined as
\begin{equation}
    R_X(\theta)
    =
    \exp
    \left(
    -i\frac{\theta}{2}X
    \right),
\end{equation}
\begin{equation}
    R_Y(\theta)
    =
    \exp
    \left(
    -i\frac{\theta}{2}Y
    \right),
\end{equation}
and
\begin{equation}
    R_Z(\theta)
    =
    \exp
    \left(
    -i\frac{\theta}{2}Z
    \right),
\end{equation}
where $X$, $Y$, and $Z$ correspond to the Pauli operators. Their matrix representations are
\begin{equation}
X
=
\begin{bmatrix}
0 & 1\\
1 & 0
\end{bmatrix},
\qquad
Y
=
\begin{bmatrix}
0 & -i\\
i & 0
\end{bmatrix},
\qquad
Z
=
\begin{bmatrix}
1 & 0\\
0 & -1
\end{bmatrix}.
\end{equation}

For the $q$-th qubit, the encoding transformation can be expressed as
\begin{equation}
U_{\mathrm{enc}}^{(q)}
=
R_Y(\phi_{q,4})
R_X(\phi_{q,3})
R_Z(\phi_{q,2})
R_Y(\phi_{q,1}),
\end{equation}
where $\phi_{q,k}$ denotes a rotation parameter derived from the input token representations. The complete encoding transformation is then
\begin{equation}
U_{\mathrm{enc}}
(\mathbf{x})
=
\bigotimes_{q=1}^{n}
U_{\mathrm{enc}}^{(q)}
(\mathbf{x}),
\end{equation}
where $\mathbf{x}$ denotes the classical feature representation obtained from the input tokens. The encoded quantum state becomes
\begin{equation}
|\psi_{\mathrm{enc}}(\mathbf{x})\rangle
=
U_{\mathrm{enc}}(\mathbf{x})
|0\rangle^{\otimes n}.
\end{equation}

The use of rotations around multiple Bloch-sphere axes provides a flexible mechanism for embedding classical information into both the amplitudes and relative phases of the quantum state. Specifically, $R_X$ and $R_Y$ operations modify population distributions between the computational basis states, whereas $R_Z$ primarily modifies their relative phases. The combined encoder can therefore generate a richer quantum representation than a single-axis rotation scheme.

After token encoding, the quantum state is processed by the trainable quantum layers shown in the central region of Fig.~\ref{fig:quantum layer}. These layers consist primarily of parameterized $U_3$ gates and entangling interactions between qubits. A general $U_3$ gate can be written as
\begin{equation}
U_3(\theta,\phi,\lambda)
=
\begin{bmatrix}
\cos(\theta/2)
&
-e^{i\lambda}\sin(\theta/2)
\\
e^{i\phi}\sin(\theta/2)
&
e^{i(\phi+\lambda)}
\cos(\theta/2)
\end{bmatrix}.
\end{equation}
The parameters $\theta$, $\phi$, and $\lambda$ are trainable quantities that are iteratively optimized during model training.

The trainable single-qubit transformation for the $q$-th qubit at layer $l$ can therefore be denoted by
\begin{equation}
U_{q}^{(l)}
=
U_3
\left(
\theta_{q}^{(l)},
\phi_{q}^{(l)},
\lambda_{q}^{(l)}
\right).
\end{equation}
Combining the gates across all qubits yields
\begin{equation}
U_{\mathrm{rot}}^{(l)}
=
\bigotimes_{q=1}^{n}
U_q^{(l)}.
\end{equation}

In addition to independent single-qubit rotations, the circuit contains entangling connections between the qubits. These operations are represented by vertical connections and control points in Fig.~\ref{fig:quantum layer}. Their function is to introduce correlations between quantum subsystems and thereby allow information encoded in individual token-related features to interact within the joint Hilbert space. An entangling transformation may be represented generically as
\begin{equation}
U_{\mathrm{ent}}^{(l)}
=
\prod_{(i,j)\in\mathcal{E}}
U_{\mathrm{ent}}^{(i,j)},
\end{equation}
where $\mathcal{E}$ denotes the set of connected qubit pairs.

A complete trainable quantum layer can therefore be expressed as
\begin{equation}
U_{\mathrm{layer}}^{(l)}
=
U_{\mathrm{ent}}^{(l)}
U_{\mathrm{rot}}^{(l)}.
\end{equation}
For a circuit containing $L$ repeated trainable layers, the full variational unitary operation becomes
\begin{equation}
U_{\mathrm{QML}}
(\boldsymbol{\Theta})
=
\prod_{l=1}^{L}
U_{\mathrm{layer}}^{(l)}
(\boldsymbol{\Theta}^{(l)}),
\end{equation}
where
\begin{equation}
\boldsymbol{\Theta}
=
\left\{
\boldsymbol{\Theta}^{(1)},
\boldsymbol{\Theta}^{(2)},
\ldots,
\boldsymbol{\Theta}^{(L)}
\right\}
\end{equation}
contains all trainable parameters of the quantum model.

Consequently, the quantum state after the complete variational circuit can be expressed as
\begin{equation}
|\psi(\mathbf{x},\boldsymbol{\Theta})\rangle
=
U_{\mathrm{QML}}
(\boldsymbol{\Theta})
U_{\mathrm{enc}}
(\mathbf{x})
|0\rangle^{\otimes n}.
\end{equation}
The resulting state represents a joint nonlinear transformation of the input token features and the trainable quantum parameters.

One important feature of this architecture is that the quantum state evolves in an exponentially large Hilbert space. For $n$ qubits, a general state can be written as
\begin{equation}
|\psi\rangle
=
\sum_{j=0}^{2^n-1}
\alpha_j
|j\rangle,
\end{equation}
subject to the normalization condition
\begin{equation}
\sum_{j=0}^{2^n-1}
|\alpha_j|^2
=
1.
\end{equation}
Although this exponentially large state space does not automatically imply a computational advantage, it provides a high-dimensional representation in which trainable phase relationships, superposition, and entanglement can be exploited to construct non-classical feature transformations.

The repeated sequence of gray and yellow $U_3$ gates in Fig.~\ref{fig:quantum layer} indicates multiple variational transformations. The ellipsis in the center of the trainable region denotes that the architecture can contain additional layers beyond those explicitly illustrated. Increasing the number of variational layers may improve circuit expressibility, but it also increases the depth of the quantum circuit and the number of trainable parameters. Consequently, practical implementations must balance representational capacity against quantum hardware constraints such as gate errors, decoherence, and execution cost.

After the trainable quantum transformations, each qubit is measured in the Pauli-$Z$ basis. For the $q$-th output qubit, the measured expectation value is
\begin{equation}
z_q
=
\langle
\psi(\mathbf{x},\boldsymbol{\Theta})
|
Z_q
|
\psi(\mathbf{x},\boldsymbol{\Theta})
\rangle.
\end{equation}
Since the eigenvalues of $Z_q$ are $+1$ and $-1$, the expectation value is bounded by
\begin{equation}
-1
\leq
z_q
\leq
1.
\end{equation}
The measurements obtained from all output qubits are collected into a classical vector,
\begin{equation}
\mathbf{z}
=
\left[
z_1,z_2,\ldots,z_n
\right]^{T}.
\end{equation}

On actual quantum hardware, expectation values are estimated through repeated executions of the circuit. For example, the expectation value of the Pauli-$Z$ operator can be approximated as
\begin{equation}
\langle Z\rangle
\approx
\frac{N_0-N_1}
{N_0+N_1},
\end{equation}
where $N_0$ and $N_1$ represent the numbers of measurements yielding $|0\rangle$ and $|1\rangle$, respectively. A larger number of measurement shots generally reduces statistical uncertainty, but also increases computational cost.

The measured expectation values are then transferred to a classical softmax layer. If each measurement output corresponds to a class logit, the predicted probability for class $k$ is
\begin{equation}
p_k
=
\frac{\exp(z_k)}
{\sum_{j=1}^{C}
\exp(z_j)},
\end{equation}
where $C$ represents the number of classes. The probability vector satisfies
\begin{equation}
0
\leq
p_k
\leq
1,
\end{equation}
and
\begin{equation}
\sum_{k=1}^{C}
p_k
=
1.
\end{equation}
The final predicted label is therefore
\begin{equation}
\hat{y}
=
\arg\max_{k}
p_k.
\end{equation}
The horizontal bars on the right-hand side of Fig.~\ref{fig:quantum layer} illustrate the resulting class-probability distribution, with longer bars corresponding to classes with larger predicted probabilities.

For supervised classification, the circuit parameters can be trained by minimizing the cross-entropy loss,
\begin{equation}
\mathcal{L}
=
-
\sum_{k=1}^{C}
y_k
\log p_k,
\end{equation}
where $y_k$ denotes the target label distribution. The optimal circuit parameters are obtained as
\begin{equation}
\boldsymbol{\Theta}^{*}
=
\arg\min_{\boldsymbol{\Theta}}
\mathcal{L}
(\boldsymbol{\Theta}).
\end{equation}
A classical optimizer can update the quantum parameters using
\begin{equation}
\boldsymbol{\Theta}_{t+1}
=
\boldsymbol{\Theta}_{t}
-
\eta
\nabla_{\boldsymbol{\Theta}}
\mathcal{L},
\end{equation}
where $\eta$ denotes the learning rate.

For suitable parameterized gates, gradients can be evaluated through the parameter-shift rule. For an expectation value $f(\theta)$ depending on a quantum parameter $\theta$, the derivative can be expressed as
\begin{equation}
\frac{\partial f}
{\partial\theta}
=
\frac{1}{2}
\left[
f\left(\theta+\frac{\pi}{2}\right)
-
f\left(\theta-\frac{\pi}{2}\right)
\right].
\end{equation}
This method permits gradient-based optimization without requiring direct differentiation through the internal dynamics of the quantum processor.

From a natural language processing perspective, the proposed architecture can be interpreted as a token-based quantum feature extractor. The classical token sequence is first embedded and compressed into a manageable number of numerical features. These features determine the quantum rotation angles, while the trainable variational layers learn correlations among the encoded features. Unlike a conventional neural network, in which hidden representations are described by vectors of real-valued activations, the intermediate representation in the quantum model is a complex-valued quantum state containing amplitudes and phases. Interactions between qubits may consequently generate correlations that cannot be represented simply as independent feature transformations.

The complete computational pipeline can be summarized as
\begin{equation}
\mathcal{T}
\rightarrow
\mathbf{E}
\rightarrow
\boldsymbol{\phi}
\rightarrow
|\psi_{\mathrm{enc}}\rangle
\rightarrow
|\psi(\boldsymbol{\Theta})\rangle
\rightarrow
\langle Z\rangle
\rightarrow
\mathbf{p},
\end{equation}
where $\mathcal{T}$ denotes the original token sequence, $\mathbf{E}$ denotes the corresponding classical token embeddings, $\boldsymbol{\phi}$ represents the encoding angles, $|\psi_{\mathrm{enc}}\rangle$ is the encoded quantum state, $|\psi(\boldsymbol{\Theta})\rangle$ is the trainable quantum representation, $\langle Z\rangle$ denotes measured expectation values, and $\mathbf{p}$ denotes the final class-probability distribution.

An important practical consideration is the relationship between sequence length and available qubit resources. Modern language models commonly operate on sequences containing hundreds or thousands of tokens, whereas current quantum devices contain considerably fewer high-quality logical or physical qubits suitable for variational algorithms. Therefore, direct one-to-one mapping between all tokens and qubits is generally impractical. Dimensionality reduction, token pooling, feature compression, or hybrid classical embedding layers may be required before quantum encoding. The quantum circuit can therefore be regarded as a compact trainable processing module rather than a direct replacement for the complete classical language-processing pipeline.

Furthermore, the depth of the trainable circuit must be carefully controlled. Although additional $U_3$ and entangling layers can increase the expressive power of the variational model, deeper circuits may suffer from accumulated hardware noise, decoherence, and optimization difficulties. In particular, highly expressive parameterized quantum circuits may encounter barren-plateau behavior, in which the magnitude of the loss gradient becomes extremely small as the number of qubits or circuit depth increases. Circuit architecture, initialization strategy, connectivity, and observable selection are therefore important considerations for scalable QML implementations.

Overall, the architecture shown in Fig.~\ref{fig:quantum layer} provides a representative framework for integrating token-based language representations with variational quantum computation. Classical tokens are transformed into continuous angular parameters and encoded into quantum states using sequences of $R_Y$, $R_Z$, and $R_X$ rotations. The resulting state is subsequently processed by repeated trainable $U_3$ transformations and entangling operations, allowing information from different quantum features to interact in a joint Hilbert space. Pauli-$Z$ measurements convert the final quantum state into classical expectation values, and a softmax operation produces the final class-probability distribution. The architecture therefore establishes an end-to-end hybrid quantum--classical framework in which token encoding, variational quantum feature transformation, measurement, and classical decision making are combined for classification-oriented quantum natural language processing applications.

\section{Experiments}\label{sec:results}
\subsection{Experimental setup}
\textbf{Datasets. }
We evaluated KQT-Med using two publicly available medical question-answer datasets: MedQA\footnote{https://github.com/jind11/MedQA} \cite{b8} and MedMCQA\footnote{https://github.com/medmcqa/medmcqa}~\cite{b30}. Both datasets are designed to benchmark the capabilities of LLMs to answer questions from real-world medical exams.
\noindent \\
\textbf{MedQA}~\cite{b8} is a multiple-choice question dataset based on medical licensing exams from the United States, Mainland China, and Taiwan. This study specifically focuses on the U.S. subset, which follows the format of the US Medical Licensing Examination (USMLE) and contains 12,723 English-language questions. Each question includes a clinical scenario and five answer choices, designed to assess advanced medical knowledge and reasoning. MedQA serves as a challenging and valuable benchmark for evaluating the performance of medical question-answering systems.

\textbf{MedMCQA}~\cite{b30} is a large-scale dataset comprising approximately 194,000 multiple-choice questions spanning around 2,400 healthcare topics across 21 medical subjects. The questions are sourced from India's highly competitive medical entrance exams, AIIMS and NEET PG, and reflect a wide range of medical knowledge areas, making the dataset particularly challenging. A key strength of MedMCQA is that all questions were authored and curated by medical experts, ensuring high quality and accuracy. Each question includes four answer options, labeled from 0 to 3. Detailed dataset statistics are provided in Table~\ref{tab1}.
\begin{table}[htbp]
\caption{Statistics of the experimental datasets}
\begin{center}
\begin{tabular}{c|c|c}
\hline
\textbf{Metric} & \textbf{\textit{MedQA-USMLE}}  & \textbf{\textit{MedMCQA}}\\
\hline
\# of questions in training dataset  & 10178  & 182822 \\
\hline
\# of questions in testing dataset  & 1273  & 6150 \\
\hline
\# of questions in validation dataset  & 1273  & 4183 \\
\hline
\end{tabular}
\label{tab1}
\end{center}
\end{table}

\textbf{Evaluation Protocol.}
To evaluate the effectiveness of our proposed approach, we use accuracy as the performance metric, defined as the ratio of correctly answered questions to the total number of questions in the test set.\\
\textbf{Implementation Details. }
The medical question-answering framework evaluated on MedQA-USMLE and MedMCQA comprises two principal components: a knowledge retrieval module and a specialized Quantum Transformer module. The retrieval component employs \textbf{Stella} to generate 768-dimensional embeddings and uses cosine similarity to identify the most relevant passages for each input question. DeepSeek-R1-Distill-Llama-70B serves as the foundation model for the conventional Transformer layer of Figure~\ref{fig knowledge quantum transformer pipeline}. Module 3, illustrated in Figure~\ref{fig knowledge quantum transformer pipeline}, incorporates the Quantum Transformer, which builds upon the QISA ~\cite{b33} architecture through targeted modifications designed to support phase-aware representation learning and improve model performance.

Supervised fine-tuning (SFT) was performed on an English instruction-tuned backbone using full-parameter optimization. The initial learning rate was set to $5 \times 10^{-5}$, with a cosine learning-rate decay schedule applied throughout training. Float16 precision was used to reduce memory requirements while maintaining numerical stability. The maximum input sequence length was set to 20,480 tokens, allowing the model to process extended retrieval-augmented generation (RAG) inputs. Training employed a micro-batch size of 2 and 8 gradient-accumulation steps over 2 epochs. The training loss was calculated exclusively over non-padding assistant tokens. Checkpoint selection was based on option accuracy measured on the validation set.

During inference, the context length was configured to 128k tokens. Model accuracy was determined by comparing each predicted answer choice with its corresponding ground-truth label. To facilitate transparent evaluation and reproducibility, individual predictions and aggregate evaluation statistics were recorded.

%We utilized the MedQA-USMLE\footnote{https://github.com/jind11/MedQA} datasets with 5 options and MedMCQA\footnote{https://github.com/medmcqa/medmcqa}. 

\subsection{Results and Analysis}

\begin{table*}[htbp]
\centering
\caption{Ablation study of the quantum transformer on the MedQA-USMLE and MedMCQA datasets. Accuracy (\%) is reported for the basic model, retrieval-augmented generation (RAG) with Top-10 and Top-20 retrieved knowledge, and their combinations with quantum transformer modules using 4, 6, or 8 qubits and 6--8 quantum blocks. The best result for each dataset is highlighted in bold.}
\label{tab:quantum_transformer_ablation}
\resizebox{\textwidth}{!}{%
\begin{tabular}{llccc}
\toprule
\textbf{Dataset} &
\textbf{Model configuration} &
\textbf{6 blocks} &
\textbf{7 blocks} &
\textbf{8 blocks} \\
\midrule

\multirow{12}{*}{\textbf{MedQA-USMLE}}
& Basic model (original questions)
& \multicolumn{3}{c}{67.40\%} \\

& Basic model + RAG (Top-10)
& \multicolumn{3}{c}{76.28\%} \\

& Basic model + RAG (Top-20)
& \multicolumn{3}{c}{77.69\%} \\

\cmidrule(lr){2-5}

& Basic model + Quantum Transformer (4 qubits)
& 48.58\% & 49.28\% & 50.60\% \\

& Basic model + Quantum Transformer (6 qubits)
& 47.20\% & 50.12\% & 51.50\% \\

& Basic model + Quantum Transformer (8 qubits)
& 49.50\% & 51.92\% & 53.00\% \\

\cmidrule(lr){2-5}

& \makecell[l]{Basic model + RAG (Top-10) +\\
Quantum Transformer (4 qubits)}
& 88.52\% & 89.15\% & 90.30\% \\

& \makecell[l]{Basic model + RAG (Top-10) +\\
Quantum Transformer (6 qubits)}
& 85.96\% & 86.82\% & 90.20\% \\

& \makecell[l]{Basic model + RAG (Top-10) +\\
Quantum Transformer (8 qubits)}
& 88.85\% & 87.75\% & \textbf{90.40\%} \\

\cmidrule(lr){2-5}

& \makecell[l]{Basic model + RAG (Top-20) +\\
Quantum Transformer (4 qubits)}
& 85.62\% & 86.91\% & 89.90\% \\

& \makecell[l]{Basic model + RAG (Top-20) +\\
Quantum Transformer (6 qubits)}
& 87.27\% & 85.95\% & 90.20\% \\

& \makecell[l]{Basic model + RAG (Top-20) +\\
Quantum Transformer (8 qubits)}
& 87.85\% & 87.82\% & 89.80\% \\

\midrule

\multirow{12}{*}{\textbf{MedMCQA}}
& Basic model (original questions)
& \multicolumn{3}{c}{61.77\%} \\

& Basic model + RAG (Top-10)
& \multicolumn{3}{c}{69.18\%} \\

& Basic model + RAG (Top-20)
& \multicolumn{3}{c}{69.73\%} \\

\cmidrule(lr){2-5}

& Basic model + Quantum Transformer (4 qubits)
& 51.55\% & 59.95\% & 61.70\% \\

& Basic model + Quantum Transformer (6 qubits)
& 57.86\% & 58.82\% & 61.10\% \\

& Basic model + Quantum Transformer (8 qubits)
& 53.50\% & 55.83\% & 61.90\% \\

\cmidrule(lr){2-5}

& \makecell[l]{Basic model + RAG (Top-10) +\\
Quantum Transformer (4 qubits)}
& 72.75\% & 76.61\% & 79.90\% \\

& \makecell[l]{Basic model + RAG (Top-10) +\\
Quantum Transformer (6 qubits)}
& 75.84\% & 76.94\% & 80.00\% \\

& \makecell[l]{Basic model + RAG (Top-10) +\\
Quantum Transformer (8 qubits)}
& 75.81\% & 78.59\% & 80.30\% \\

\cmidrule(lr){2-5}

& \makecell[l]{Basic model + RAG (Top-20) +\\
Quantum Transformer (4 qubits)}
& 75.81\% & 77.62\% & 80.40\% \\

& \makecell[l]{Basic model + RAG (Top-20) +\\
Quantum Transformer (6 qubits)}
& 75.94\% & 78.51\% & 80.90\% \\

& \makecell[l]{Basic model + RAG (Top-20) +\\
Quantum Transformer (8 qubits)}
& 77.86\% & 79.62\% & \textbf{81.40\%} \\

\bottomrule
\end{tabular}%
}
\end{table*}

Table~\ref{tab:quantum_transformer_ablation} summarizes the performance of the proposed quantum transformer under different numbers of quantum blocks and qubits on the MedQA-USMLE and MedMCQA datasets. For MedQA-USMLE, the basic model achieves an accuracy of 67.40\%, while incorporating RAG improves the performance to 76.28\% with Top-10 retrieval and 77.69\% with Top-20 retrieval. In contrast, the standalone quantum transformer does not outperform the baseline, with accuracies ranging from 47.20\% to 53.00\%. However, integrating the quantum transformer with RAG produces substantial improvements. With Top-10 retrieval, the best accuracy reaches 90.40\% using 8 qubits and 8 blocks, representing a gain of 23.00 percentage points over the basic model. The Top-20 configuration also performs strongly, achieving up to 90.20\%.

A similar trend is observed on MedMCQA. The basic model obtains 61.77\%, which increases to 69.18\% and 69.73\% using Top-10 and Top-20 RAG, respectively. The standalone quantum transformer achieves a maximum accuracy of 61.90\%, whereas combining it with retrieval augmentation leads to considerably better results. Under Top-10 retrieval, accuracy increases progressively with the number of quantum blocks, reaching 80.30\% with 8 qubits and 8 blocks. The best overall MedMCQA performance is 81.40\%, achieved by the Top-20 RAG configuration with 8 qubits and 8 blocks.

Overall, the results indicate that the quantum transformer is most effective when integrated with external knowledge retrieval. Increasing the number of quantum blocks generally improves performance, particularly in RAG-enhanced configurations. The consistent gains across both datasets suggest that retrieval augmentation and quantum-based representation learning provide complementary benefits for medical question answering.

\begin{table}[ht]
\centering
\caption{Comparison of experimental results on MedQA-USMLE and MedMCQA benchmarks with baseline approaches\cite{b37}\cite{b39}\cite{b40}\cite{b41}.}
\label{tab:quantum_transformer_comparision}
%\scriptsize
%\tiny
\begin{tabular}{l|c|c}
\hline
\textbf{Model} & \textbf{MedQA-USMLE} & \textbf{MedMCQA} \\
\hline
\multicolumn{3}{l}{\textit{Results with standard prompts}} \\

LLama2-7B & 25.06 & 33.56\\
LLama2-13B & 33.15 & 37.25 \\
ChatGLM-6B & 25.22 & 32.44 \\
Galactica-6.7B & 27.65 & 26.68 \\
\hline
\multicolumn{3}{l}{\textit{Results with specific system meta instructions}} \\
MPT-7B-Instruct & 22.15 & 26.87 \\
Vicuna(FastChat)-13B & 27.97 & 34.07 \\
Vicuna(FastChat)-7B & 23.72 & 30.55 \\
Alpaca-LoRA & 23.49 & 28.54 \\
Stanford Alpaca-7B & 24.90 & 32.7 \\
\hline
Llama3-8B & 42.97 \\
QWEN1.5-14B & 45.01 \\
GPT 3.5 & 44.62 & 50.08\\
GPT 4 1.76T & 74.71 & 69.52\\
GPT-4o & 87.80 & 76.60\\
GPT-4o-MINI & 73.40 & 66.00\\
DeepSeek-V3 671B & 79.30 & 74.30\\
DeepSeek-R1 70B & 30.50 & --\\
DeepSeek-R1 671B & 92.00 & 81.90\\
o1  & \textbf{95.70} & 82.90\\
o3-mini  & 91.80 & 76.30\\
GPT-5 & \textbf{94.27} & \textbf{91.10}\\

\hline
\textbf{Ours} & \textbf{\textcolor{blue}{90.40}} & \textbf{\textcolor{blue}{81.40}} \\
\hline
\end{tabular}
\label{tab:tab5}
\end{table}
%----------------------------------------------------------------------

Table~\ref{tab:quantum_transformer_comparision} compares the proposed method with representative open-source and proprietary large language models on the MedQA-USMLE and MedMCQA benchmarks. The proposed model achieves accuracies of 90.40\% and 81.40\%, respectively, substantially outperforming conventional open-source baselines such as LLaMA2, ChatGLM, Vicuna, and Alpaca, as well as stronger models including GPT-3.5, GPT-4, GPT-4o-mini, and DeepSeek-V3. On MedQA-USMLE, our method also exceeds GPT-4o (87.80\%) and approaches the performance of DeepSeek-R1 671B (92.00\%), o3-mini (91.80\%), GPT-5 (94.27\%), and o1 (95.70\%). On MedMCQA, the proposed approach achieves 81.40\%, closely matching DeepSeek-R1 671B (81.90\%) and o1 (82.90\%), although GPT-5 obtains the highest accuracy of 91.10\%. These results demonstrate that the proposed architecture provides competitive medical question-answering performance relative to substantially larger state-of-the-art language models.

\begin{figure}[htbp]
\centerline{\includegraphics[width=1.0\linewidth]{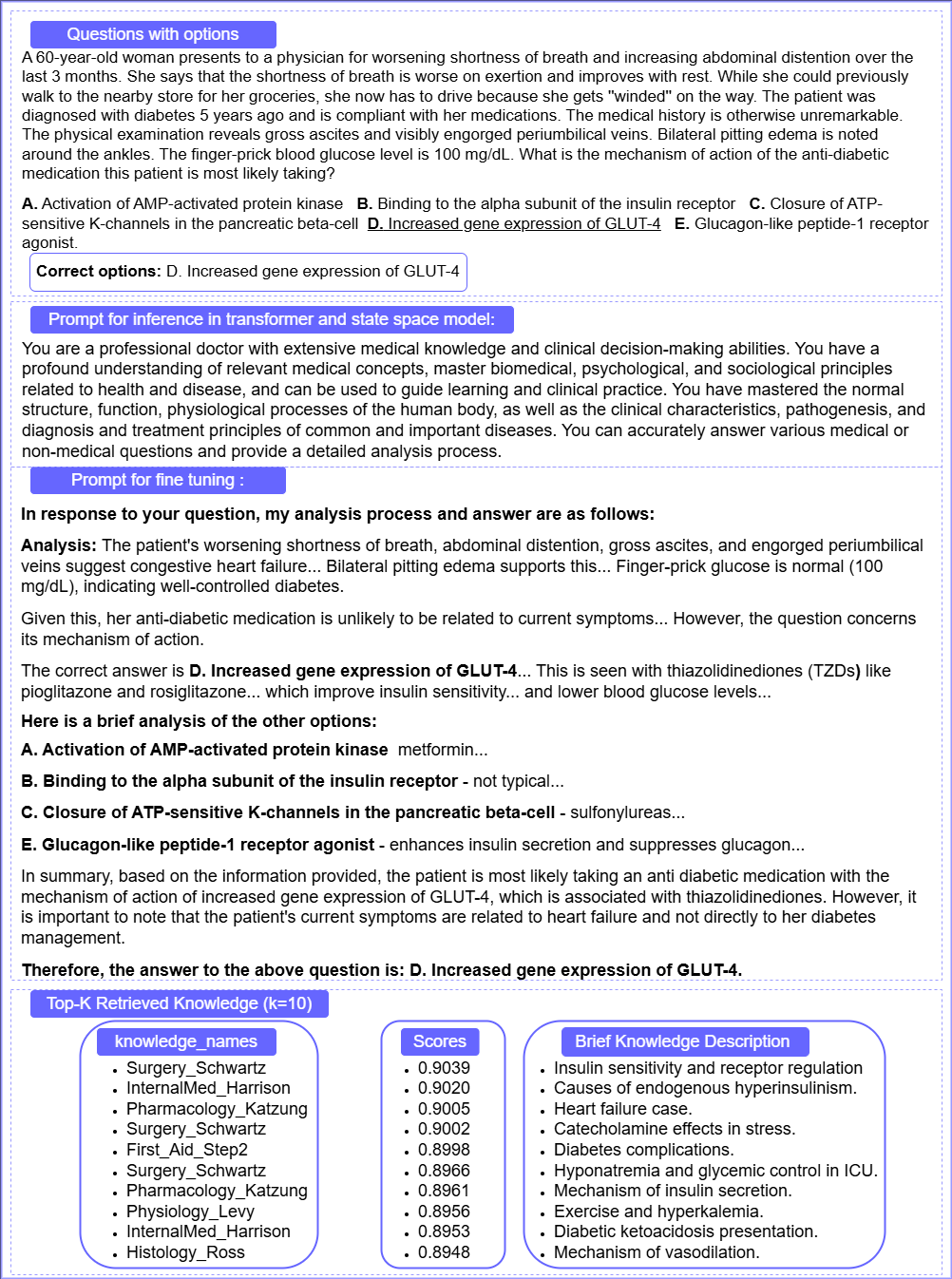}}
\caption{Qualitative example of medical question answering using state space and transformer-based models. The prompt guides the model to perform clinical reasoning based on structured medical knowledge.} 
\label{fig0}
\end{figure}

\section{Conclusion}
\label{sec:conclusion}
This study presents KQT-Med, a new architecture comprising a knowledge retriever and a specialist designed using transformer and quantum machine learning. The model achieved 90.40 percent accuracy on USMLE and 81.40 percent on MedMCQA, demonstrating its ability to handle complex medical tasks.

The ablation study highlights the essential contributions of the core components, such as the quantum transformer, which plays a key role in performing contextual reasoning over retrieved knowledge. The best performance is obtained by combining these modules in a balanced manner, illustrating their complementary nature, which is crucial to robust outcomes. This study highlights the importance of carefully coordinating the generation and validation modules to build systems that are reliable and efficient in answering medical questions.

The proposed model has several limitations. The retrieval database should be further structured as a knowledge graph, while explainable and uncertainty-aware reasoning require improvement. Moreover, the model should incorporate clarification mechanisms when user queries provide insufficient information.

Future work will focus on extending the framework to multimodal medical question answering by integrating medical images and electronic health records, and on adaptive retrieval from continuously updated biomedical knowledge sources. We also plan to investigate explainable and uncertainty-aware reasoning to improve the transparency and reliability of model predictions. Finally, evaluating the proposed framework across diverse clinical settings, while incorporating privacy-preserving learning and efficient deployment strategies, will be essential to supporting real-world healthcare applications.

\section*{Acknowledgment}
This study is funded by Guangzhou Zhiyi Vector Cloud Technology, a leading Chinese healthcare AI company. Their products enhance efficiency for doctors and medical experts in managing healthcare tasks.
\bibliographystyle{unsrt}
\bibliography{references}
\end{document}